\ifdefined\XeTeXversion
  \DeclareFontFamily{TU}{ptm}{}
  \DeclareFontShape{TU}{ptm}{m}{n}{<-> "[texgyretermes-regular.otf]:mapping=tex-text;"}{}
  \DeclareFontShape{TU}{ptm}{m}{it}{<-> "[texgyretermes-italic.otf]:mapping=tex-text;"}{}
  \DeclareFontShape{TU}{ptm}{bx}{n}{<-> "[texgyretermes-bold.otf]:mapping=tex-text;"}{}
  \DeclareFontShape{TU}{ptm}{bx}{it}{<-> "[texgyretermes-bolditalic.otf]:mapping=tex-text;"}{}
\fi
\documentclass[letterpaper, 10 pt, conference]{ieeeconf}
\IEEEoverridecommandlockouts
\usepackage{iftex}
\ifXeTeX
  \usepackage{fontspec}
\fi

\usepackage{cite}
\usepackage{amsmath,amssymb,amsfonts}
\usepackage{graphicx}
\usepackage{booktabs}
\usepackage{multirow}
\usepackage{array}
\usepackage[table]{xcolor}
\definecolor{rankink}{RGB}{0,86,78}
\newcommand{\bopfirst}{\makebox[0pt][l]{\kern.12em\raisebox{.39em}[0pt][0pt]{\color{rankink}\bfseries\fontsize{5}{5}\selectfont 1st}}}
\newcommand{\bopscore}[1]{\makebox[2.25em][r]{#1}}
\newcommand{\bopwinner}[1]{\makebox[2.25em][r]{\textbf{#1}}\bopfirst}
\definecolor{oursbg}{RGB}{226,240,247}
\definecolor{groupbg}{RGB}{242,242,242}
\newenvironment{IEEEkeywords}{\par\noindent\textbf{\textit{Index Terms}---}}{\par}
\usepackage{xspace}
\usepackage{url}
\usepackage[hidelinks]{hyperref}
\usepackage[protrusion=true,expansion=false]{microtype}

\newcommand{\authornames}{Yang Liu, Liuzhao Li, and Xiang Gao}
\newcommand{\affiliation}{Genisom AI, Beijing, China}

\newcommand{\method}{Metric6D\xspace}

\hypersetup{pdfauthor={\authornames},pdftitle={Metric6D: Zero-Shot 3D Object Perception via Hierarchical Hypothesis Reasoning}}

\begin{document}

\title{Metric6D: Zero-Shot 3D Object Perception\\via Hierarchical Hypothesis Reasoning}

\author{\authornames\textsuperscript{\ensuremath{\ast}}%
\thanks{All authors are with \affiliation. \textsuperscript{\ensuremath{\ast}}\,Corresponding author: Xiang Gao (e-mail: gao.xiang.thu@gmail.com).}}

\maketitle

% =====================================================================
% ABSTRACT
% =====================================================================
\begin{abstract}
Zero-shot 3D object perception aims to detect, segment, and estimate the 6D poses of unseen objects given only their 3D models. Existing pipelines typically suffer from premature commitment to object identity, unverified pose updates, and shape-agnostic duplicate suppression. Such decisions may discard valid hypotheses before sufficient geometric evidence is available. To address this limitation, we introduce \method, a unified framework that resolves identity, pose, and instance ambiguities through hierarchical hypothesis reasoning. First, the framework decouples identity retrieval from orientation estimation and retains multiple candidate identities under visual ambiguity, each initialized with diverse pose candidates. Second, pose hypotheses are refined through bidirectional interaction between observed and rendered features, with alignment reassessed after each update. Third, \method ranks competing identities by combining appearance and pose scores, then uses 3D geometry to suppress duplicates and obtain a unified set of object instances. This unified representation enables 6D detection, 6D localization, 2D detection, and instance segmentation using a single RGB model trained on synthetic data. It further supports RGB-D inference without additional training. Experiments across 13 BOP benchmarks show that \method achieves state-of-the-art RGB performance and matches leading RGB-D methods. The trained model weights and code for inference and evaluation are \href{https://github.com/gaoxiang12/Metric6D}{publicly available}.
\end{abstract}


% =====================================================================
% I. INTRODUCTION
% =====================================================================

\section{Introduction}
\label{sec:intro}

Estimating the 6D poses, 2D bounding boxes, and segmentation masks of rigid objects in cluttered scenes is fundamental to robotic manipulation, industrial bin-picking, and mixed reality~\cite{Xiang2018PoseCNN,Hodan2018BOP,Hodan2024BOP23}. Closed-set instance-level estimators achieve high precision when trained on target-specific images~\cite{MetricEPOS2020,MetricCosyPose2020,Su2022ZebraPose,MetricSurfEmb2022,Liu2025GDRNPP}. However, these methods typically require additional annotated data and retraining for each new object, limiting their scalability. Recent zero-shot methods address this limitation by combining transferable visual representations from foundation models with object-specific geometric priors from 3D models~\cite{MetricFoundPose2024,MetricSAM6D2024}. These methods can thus identify previously unseen objects and estimate their 6D poses without further training~\cite{MetricSAM6D2024,Metric3PT2026}.

Despite these advances, recognizing unseen objects in cluttered scenes remains challenging. When an object is partially occluded, several candidate models may all be consistent with the same visible features. Pose estimation can help resolve this ambiguity by revealing how well each candidate model aligns with the observation. However, methods that select a single model based on appearance alone discard competing identities before this comparison is possible.

Similar ambiguities arise during pose refinement and instance selection. In iterative pose refinement, confidence scores and pose updates are typically derived from the same observation–render comparison. However, these scores reflect the alignment before the geometric update and may no longer accurately represent the refined poses. Consequently, pruning hypotheses without reassessing their alignment can eliminate promising candidates.

Even with accurate pose estimates, nearby detections may represent either the same object or distinct instances of the same model. Some methods suppress duplicate detections based on the distance between estimated object positions~\cite{MetricFreeZeV22025}. For example, when two elongated objects lie side by side, applying the same distance threshold in all directions may cause one detection to be discarded as a duplicate.

A central question across all three stages is when the available evidence is sufficient to discard a hypothesis. To address this question, we introduce \method, a unified framework that uses hierarchical hypothesis reasoning to recover a common set of 3D instances for all four tasks. Our main contributions are summarized as follows.

\textit{Hierarchical hypotheses over object identity and pose.} We decouple model retrieval from orientation estimation to construct a two-level hypothesis space over object identities and 6D poses. Under visual ambiguity, each candidate model is evaluated at its highest-scoring refined pose, allowing geometric evidence to revise the initial ranking based on appearance.

\textit{Bidirectional feature interaction and post-update rescoring.} We couple pose refinement with hypothesis selection through a bidirectional transformer that jointly estimates local correspondences and pose confidence. After each geometric update, the transformer reassesses alignment against the same observation to determine which pose hypotheses to retain.

\textit{Geometry-aware 3D instance selection.} We combine cross-model ranking with 3D duplicate suppression to distinguish neighboring instances from repeated detections of the same object. For candidates of the same model, an ellipsoid aligned with the estimated object axes accounts for differences in length, width, and height. When depth is available, we also compare the surfaces explained by each candidate.

\textit{Multi-task prediction from shared 3D instances.} We derive 2D boxes and masks from the same refined 3D instances used for 6D detection and localization. Projecting the full object mesh helps recover the extent of partially occluded objects. Rendering the instances together yields visible masks without separate 2D prediction heads.

\begin{figure*}[!t]
  \centering
  \includegraphics[width=.95\textwidth]{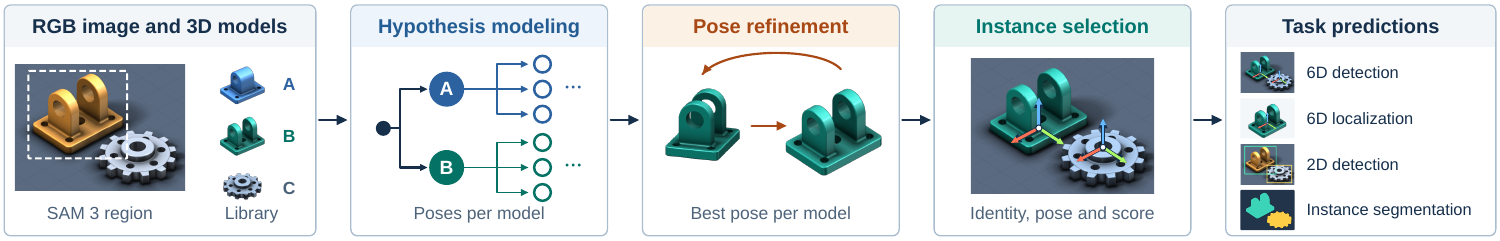}
  \caption{\textbf{Metric6D architecture.} All four tasks use the same 3D instances selected after pose refinement and cross-model ranking.}\label{fig:framework}
\end{figure*}

In the December 24, 2026 BOP leaderboard snapshot, \method ranked first among RGB methods on all four BOP-Classic tasks. It also led the RGB rankings for 2D detection on BOP-Industrial and for both detection tasks on BOP-H3.

\section{Related Work}
\label{sec:related}

\textbf{Recognizing unseen objects.}\label{sec:rw_init} Pose estimators differ in how they obtain information about a target object. With object-specific supervision, a network can learn to predict object centers, surface fragments, or surface codes~\cite{Xiang2018PoseCNN,MetricEPOS2020,Su2022ZebraPose}. For new objects, Gen6D and OnePose derive representations from reference images~\cite{Liu2023Gen6D,Sun2022OnePose}. When CAD models are available, rendering each model at known orientations relates its image appearance directly to its 3D geometry.

Rendered views support both recognition and pose estimation. For recognition, CNOS compares region proposals with rendered templates using pretrained visual features~\cite{MetricCNOS2023}. SAM-6D incorporates geometric consistency into this comparison, while MUSE estimates the uncertainty of visual similarity~\cite{MetricSAM6D2024,MetricMUSE2025}. For pose estimation, GigaPose and FoundPose use local features from retrieved views~\cite{MetricGigaPose2024,MetricFoundPose2024}. Pose estimation can in turn help resolve ambiguities in object recognition. When appearance alone is inconclusive, we compare how well competing models align with the observed image after pose refinement.

\textbf{Refining and ranking poses.}\label{sec:rw_refine} Even when object identity is known, occlusion and symmetry can make several poses consistent with a single image~\cite{MetricBOPDistrib2024}. EPOS and SurfEmb represent this ambiguity locally by allowing each image location to match multiple surface points~\cite{MetricEPOS2020,MetricSurfEmb2022}. At the pose level, MegaPose and FoundationPose refine and rank competing hypotheses~\cite{MetricMegaPose2022,MetricFoundationPose2024}, while ZePHyR assesses how well a given pose explains the observation~\cite{MetricZePHyR2021}.

Iterative refinement can change the ranking of pose hypotheses. DeepIM aligns rendered and observed images~\cite{MetricDeepIM2018}, while CIR, GenFlow, and Co-op estimate pose updates from learned correspondences~\cite{MetricCIR2022,MetricGenFlow2024,MetricCoop2025}. The 3PT-R network uses predicted confidence scores to prune hypotheses during refinement~\cite{Metric3PT2026}. A score computed before an update may no longer reflect how well the refined pose aligns with the image. \method therefore reassesses alignment before pruning.

\textbf{Distinguishing object instances in 3D.}\label{sec:rw_scene} Nearby detections may represent one object or several distinct instances. CosyPose associates detections across views~\cite{MetricCosyPose2020}, while FreeZe and MatchU use depth to align observations with model geometry~\cite{Caraffa2024FreeZe,Huang2024MatchU}. To identify duplicates, FreeZeV2 measures the distance between estimated object positions~\cite{MetricFreeZeV22025} and AlignPose measures the overlap of axis-aligned 3D boxes~\cite{MetricAlignPose2025}. The same distance can be small relative to an object's length yet exceed its width. \method accounts for this difference by measuring displacement along the estimated object axes and normalizing each component by the corresponding object dimension.

Estimated poses can also guide 2D detection and instance segmentation. 3PTv2~\cite{Kalra2026ThreePTvTwo} refines boxes by reprojection and predicts masks with a segmentation head. \method projects each mesh to obtain a full-object box and renders the meshes jointly to determine visible masks.

\section{Method}
\label{sec:method}

\subsection{Problem Formulation and Method Overview}
\label{sec:formulation}

Our goal is to recover a set of 3D object instances from which all four task outputs can be derived. The inputs are an RGB image $I$, camera intrinsics $\mathbf K$, and 3D object models $\{M_i\}$ of known physical dimensions. We represent each instance by its model identity $i$, 6D pose $\mathbf T=(\mathbf R,\mathbf t)\in\mathrm{SE}(3)$, and confidence score $S$. The pose maps a point $\mathbf X$ in the object frame to $\mathbf R\mathbf X+\mathbf t$ in the camera frame. Multiple instances may share the same identity but occupy different poses.

For each proposed region $p$, \method maintains a set of candidate models and a separate set of poses for each model (Fig.~\ref{fig:framework}). Refinement provides geometric evidence for comparing the models. We then rank the candidates across models and remove duplicate detections across regions to obtain the instance set $\mathcal D$. We describe single-view RGB inference first and introduce the additional constraints from multiple views and depth where they apply.

\begin{figure*}[!t]
  \centering
  \includegraphics[width=.95\textwidth]{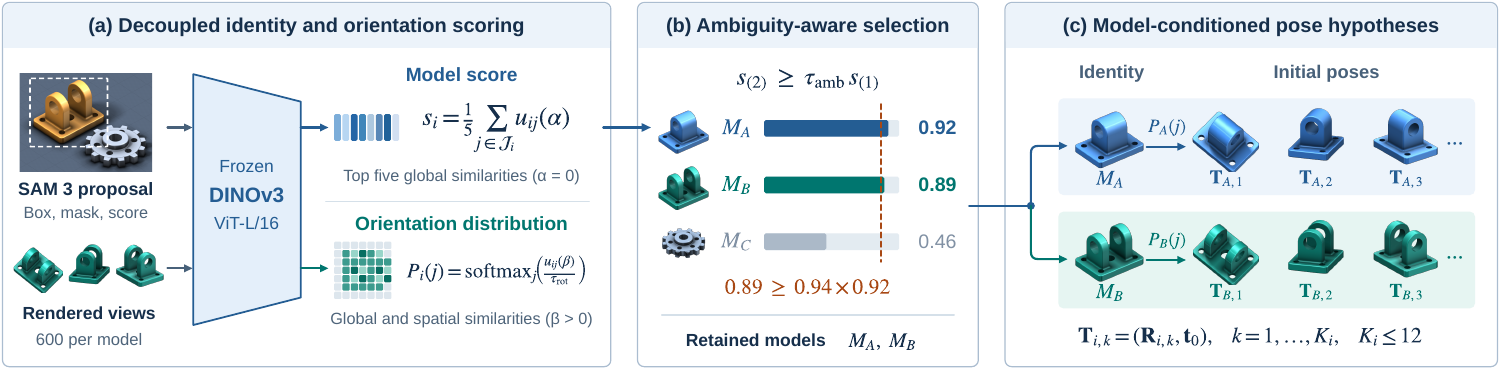}
  \caption{\textbf{Hierarchical modeling of object identity and pose.} Each retained model has its own set of initial poses. Scores are illustrative.}\label{fig:hypotheses}
\end{figure*}

\subsection{Hierarchical Hypotheses over Object Identity and Pose}
\label{sec:init}

\textit{Model retrieval and orientation estimation.} Model retrieval benefits from features that remain stable across viewpoints, whereas orientation estimation relies on their spatial arrangement (Fig.~\ref{fig:hypotheses}(a)). We derive complementary global and spatial descriptors from a single frozen DINOv3 ViT-L/16 encoder~\cite{DINOv3}.

For retrieval, we compare image proposals with a library of rendered views. Each object model has $N=600$ templates with known rotations. For an input image, SAM~3~\cite{SAM3} provides a bounding box, a mask, and a confidence score $q$ for each proposal. Both proposals and templates are encoded at $224\times224$ resolution. The global descriptor concatenates the class token with the mean of the foreground patch tokens. The spatial descriptor retains their layout by pooling patch features over a $7\times7$ grid and masking background cells. For proposal $p$ and template $j$ of model $M_i$, we denote the corresponding cosine similarities by $g_{ij}$ and $h_{ij}$, respectively.

We rank object models by the mean of their five highest global similarities $g_{ij}$ and retain up to four. For each retained model $M_i$, we combine global and spatial similarities as $u_{ij}(\lambda)=(1-\lambda)g_{ij}+\lambda h_{ij}$. Let $\mathcal{J}_i$ index the five templates with the highest $u_{ij}(\alpha)$ values. The model score $s_i$ and the orientation distribution $P_i$ are given by

\begin{equation}
  \begin{aligned}s_i &= \frac{1}{5}\sum_{j\in\mathcal{J}_i} u_{ij}(\alpha),\\[3pt] P_i(j)&=\frac{\exp\!\bigl(u_{ij}(\beta)/\tau_{\mathrm{rot}}\bigr)}{\sum_{\ell=1}^{N}\exp\!\bigl(u_{i\ell}(\beta)/\tau_{\mathrm{rot}}\bigr)}.\end{aligned}
  \label{eq:retrieval}
\end{equation}

The temperature $\tau_{\mathrm{rot}}$ controls how sharply $P_i$ concentrates on the most similar views. Using $\alpha=0$ preserves the global model ranking, while $\beta>0$ incorporates spatial information into orientation selection.

\textit{Selection of competing models.} We reject weak proposals and retain a second model when retrieval scores are close (Fig.~\ref{fig:hypotheses}(b)). Let $M_{(r)}$ denote the model at rank $r$ and $s_{(r)}$ its retrieval score. We reject the proposal if $s_{(1)}<\tau_{\mathrm{det}}$. Otherwise, we retain the highest-ranked model and include the second-ranked model if $s_{(2)}\geq\tau_{\mathrm{amb}}s_{(1)}$. After this comparison, we apply the rank discount $\gamma$ to obtain the appearance score

\begin{equation}
  S_{\mathrm{det}}(M_{(r)}\mid p)=\max\{0,s_{(r)}\}\,q^{1/4}\,\gamma^{r-1}.
  \label{eq:prior}
\end{equation}

\textit{Pose initialization.} For model $M_i$, we pair $K_i$ candidate orientations with a common translation (Fig.~\ref{fig:hypotheses}(c)). We estimate the initial depth $Z_0$ from the model diameter $D_i$, the focal lengths $f_x,f_y$, and the diagonal of the proposal box of width $w$ and height $h$. For a box centered at $(u_x,u_y)$, back-projection gives

\begin{equation}
  Z_0=\frac{D_i\sqrt{f_x f_y}}{\sqrt{w^2+h^2}},\quad \mathbf t_0=Z_0\mathbf K^{-1}[u_x,u_y,1]^{\top}.
  \label{eq:translation}
\end{equation}

The viewing direction depends on the position of the object in the image. We correct each template orientation using the minimum-angle rotation that aligns the optical axis with the ray through the center of the proposal box. We select up to eight seed orientations in descending order of $P_i$, requiring a minimum angular separation of $\theta_{\mathrm{seed}}$. We then rotate each of the two leading seeds by $180^\circ$ about each object axis and fill any remaining slots from the ranked templates. Each additional orientation must be at least $\theta_{\mathrm{add}}$ from every selected orientation. The resulting set contains up to 12 poses per model, all with translation $\mathbf t_0$.

Occlusion can reduce the apparent size of an object and bias the depth estimate in~\eqref{eq:translation}. With multiple calibrated views, we group proposals of the same model according to the proximity of their viewing rays, triangulate the object position, and combine orientation estimates in a common coordinate frame~\cite{Metric3PT2026}.

\begin{figure*}[!t]
\centering
\includegraphics[width=.965\linewidth]{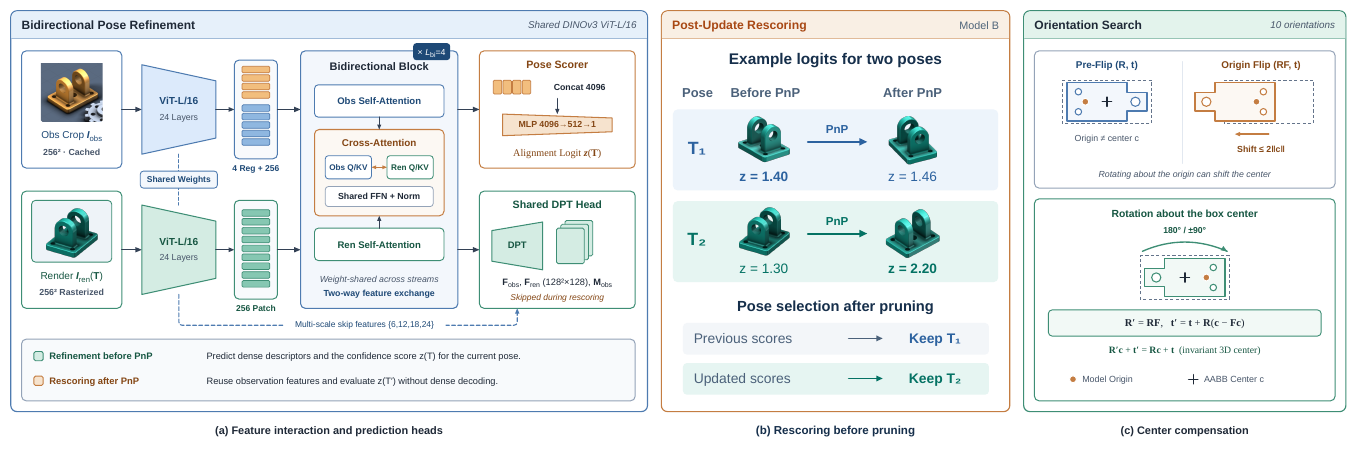}
\caption{\textbf{Bidirectional pose refinement and post-update rescoring.} (a) Rescoring skips dense decoding. (b) Pruning by the previous scores would discard the better updated pose. (c) Translation compensation preserves the box center.}\label{fig:cost}
\end{figure*}

\subsection{Pose Refinement with Post-Update Rescoring}
\label{sec:refine}

\textit{Bidirectional feature interaction.} Refining a pose requires local correspondences, whereas selecting among poses requires a measure of overall alignment. In each refinement round, we render the candidate model at all hypothesized poses and compare the resulting views with a single $256\times256$ crop of the proposed region (Fig.~\ref{fig:cost}(a)). Rendering uses the camera intrinsics adjusted for the crop. A shared ViT-L/16 backbone encodes the observed and rendered images. Before the two streams interact, the observation features depend only on the crop and can be reused across poses.

Four interaction blocks allow the observation and rendering to inform each other. Each block applies self-attention within each stream followed by bidirectional cross-attention. The observed patch tokens and four register tokens attend to the rendered patches. In parallel, the rendered patch tokens attend to the observed patches.

\textit{Correspondence and confidence prediction.} Two prediction heads use the resulting features to estimate local correspondences and overall pose confidence. A shared DPT decoder~\cite{Ranftl2021DPT} produces a $128\times128$ map of 128-dimensional descriptors for each image and a foreground probability map for the observation. The pose scorer concatenates the four updated observation registers and maps the resulting 4,096-dimensional vector to a scalar alignment logit $z(\mathbf T)$ through a multilayer perceptron with 512 hidden units.

\textit{Geometric pose update.} We match points on the rendered model to pixels in the observed image. Sampling up to 1,024 points along silhouettes and depth discontinuities gives each match a known 3D location on the mesh. We retain mutual nearest neighbors with cosine similarity above $\tau_{\mathrm{sim}}$ and observed foreground probability above $\tau_{\mathrm{fg}}$. RANSAC-PnP estimates the updated pose $\mathbf T^{\prime}$. We reject solutions with too few inliers or excessive translation changes. Among nearby solutions for the same model, we retain the one with the most inliers.

\textit{Reassessment before pruning.} The score $z(\mathbf T)$ measures alignment at the pose used to generate the correspondences. To evaluate the pose $\mathbf T^{\prime}$ estimated from those correspondences, we render each group representative again and compare it with the same observed crop (Fig.~\ref{fig:cost}(b)). This second pass reuses the cached observation features and runs the interaction blocks and pose scorer without the dense decoder. At iteration $t$, we accept an update only if the new logit is finite and satisfies

\begin{equation}
  z(\mathbf T^{\prime})-z(\mathbf T)\geq-\delta_t.
  \label{eq:rollback}
\end{equation}

The tolerance $\delta_t$ permits a larger decrease in confidence in the first round than in later rounds. If the update fails this test, we restore the previous pose and score of the representative. In single-view RGB, we rank the remaining poses by their current scores and retain the highest-scoring half, rounding up. A group of 12 poses typically decreases to 6, 3, and 2 over three rounds.

\textit{Discrete orientation search.} Local refinement can converge to an incorrect orientation when different views have similar contours. If the leading RGB hypothesis has $z(\mathbf T)>\tau_{\mathrm{probe}}$, we compare its current orientation with nine alternatives obtained by rotating the model by $180^\circ$ or $\pm90^\circ$ about each object axis. Let $\mathbf c$ denote the center of the axis-aligned bounding box in the object frame. For each rotation $\mathbf F$ about an object axis, we keep the center fixed in the camera frame (Fig.~\ref{fig:cost}(c)) by setting

\begin{equation}
  \mathbf R^{\prime}=\mathbf R\mathbf F,\qquad \mathbf t^{\prime}=\mathbf t+\mathbf R(\mathbf c-\mathbf F\mathbf c).
  \label{eq:probe}
\end{equation}

This translation compensates for the offset between the model origin and the box center, ensuring $\mathbf R^{\prime}\mathbf c+\mathbf t^{\prime}=\mathbf R\mathbf c+\mathbf t$. We refine the best alternative for two more steps only if its logit exceeds that of the current pose by more than $\Delta_{\mathrm{min}}$. The search does not require an exact symmetry model.

\textit{Training.} The refiner first learns to match image features and then to rank alternative poses. We train both stages on synthetic RGB images. The first stage combines a contrastive loss for descriptor matching with foreground supervision. The second adds a ranking loss over perturbed poses of the same model, with targets derived from symmetry-aware pose errors. This supervision trains the scorer to discriminate among poses for a given identity. For comparisons across identities, we supplement this score with the appearance evidence from retrieval.

\begin{figure*}[!t]
\centering
\includegraphics[width=.945\linewidth]{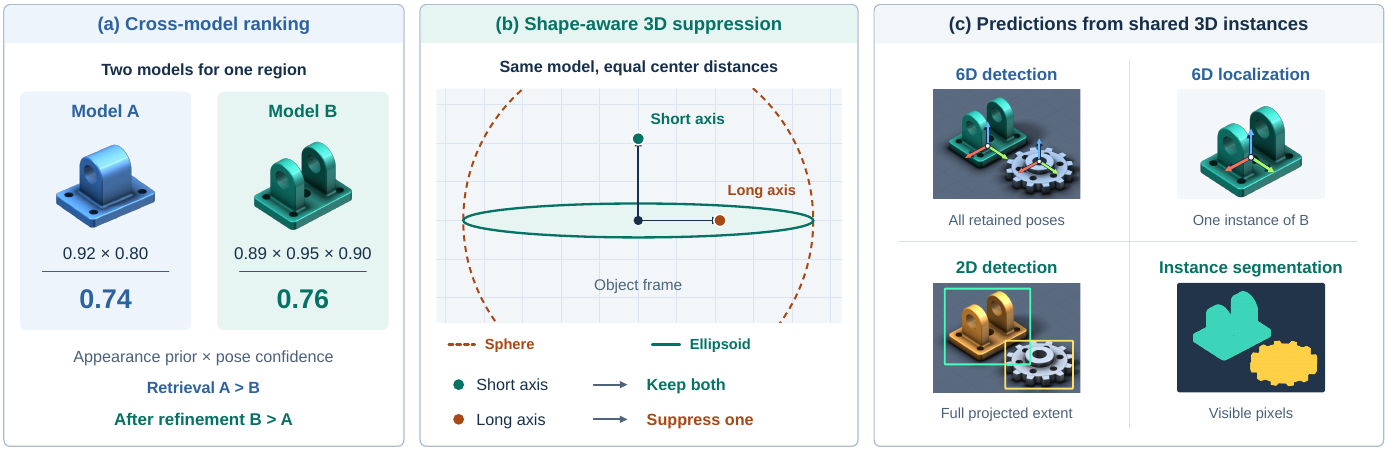}
\caption{\textbf{Geometry-aware instance selection and multi-task prediction.} (a) Pose confidence reverses the ranking in Fig.~\ref{fig:hypotheses} ($q=1$, $\gamma=0.95$). (b) At equal distances, only the offset along the long axis triggers suppression. (c) All four tasks share the retained instances.}\label{fig:instances}
\end{figure*}

\subsection{Geometry-Aware 3D Instance Selection}
\label{sec:scene}

\textit{Ranking across models.} Each model retained for proposal $p$ yields a candidate $k$ with model index $i(k)$, refined pose $\mathbf T_k^\ast$ and logit $z_k^\ast=z(\mathbf T_k^\ast)$. We rank candidates by multiplying the appearance score $A_k=S_{\mathrm{det}}(M_{i(k)}\mid p)$ from~\eqref{eq:prior} by the sigmoid of the logit (Fig.~\ref{fig:instances}(a)),

\begin{equation}
  S_k=A_k\,\sigma(z_k^\ast),\qquad \sigma(x)=\frac{1}{1+\exp(-x)}.
  \label{eq:fusion}
\end{equation}

For RGB-D input, we check the initial depth estimate against the measured depth and refine the pose using point-to-plane ICP~\cite{Besl1992ICP}. Without retraining the network, we use the agreement $d_k$ between rendered and measured depths to compute the RGB-D score

\begin{equation}
  S_k^{\mathrm{RGB\text{-}D}}=\sqrt{\max\{10^{-6},A_k\}}\,\sigma\!\left(\frac{z_k^\ast-1}{1.5}\right)d_k^{3/2}.
  \label{eq:rgbd}
\end{equation}

A model ranked second by appearance can thus become the preferred model after refinement. Multiple candidates from the same proposal can proceed to 3D suppression.

\textit{Spherical suppression.} We process candidates in descending order of $S_k$. For the current candidate $k$ and a retained candidate $m$, let $\mathbf t_k,\mathbf t_m$ denote their estimated model origins and $D_k,D_m$ their model diameters. The spherical rule suppresses $k$ if $\lVert\mathbf t_k-\mathbf t_m\rVert_2<\eta\min\{D_k,D_m\}$. For elongated objects, the diameter largely reflects their length. Applying the same radius in every direction can therefore suppress distinct instances lying side by side.

\textit{Ellipsoidal suppression.} To account for this directional difference, we scale the suppression radius along each axis of the retained object. For two candidates of the same model, this requires only the model geometry and their estimated poses. Let $D$ be the model diameter and $a_1,a_2,a_3$ the side lengths of its bounding box, with $a_{\max}=\max_\ell a_\ell$. Let $\mathbf p_j=\mathbf R_j\mathbf c+\mathbf t_j$ for $j\in\{k,m\}$. We suppress $k$ if its box center lies inside the ellipsoid aligned with the pose of $m$,

\begin{equation}
  \sum_{\ell=1}^{3}\left(\frac{[\mathbf R_m^{\top}(\mathbf p_k-\mathbf p_m)]_\ell}{b_\ell}\right)^{\!2}<1,\quad b_\ell=\eta D\,\frac{a_\ell}{a_{\max}}.
  \label{eq:ellipsoid}
\end{equation}

The longest semiaxis remains $\eta D$, while the shorter semiaxes shrink in proportion to the corresponding side lengths (Fig.~\ref{fig:instances}(b)). The narrower region along the short axes helps preserve neighboring instances that lie side by side. Candidates of different models are compared using the spherical rule.

\textit{Depth-based surface overlap.} Spatial proximity alone may be insufficient to identify duplicate detections, particularly when competing models differ in shape or coordinate origin. Given an observed depth map, we further assess whether different pose hypotheses correspond to the same physical surface.

For each candidate $k$, we compare rendered and measured depths pixel by pixel. The support set $E_k$ contains the rendered foreground pixels with valid measurements within $\epsilon_k=\max\{\epsilon_{\mathrm{abs}},\epsilon_{\mathrm{rel}}D_k\}$ of the rendered depth. We define $o_{km}=\lvert E_k\cap E_m\rvert/\min\{\lvert E_k\rvert,\lvert E_m\rvert\}$. This ratio reaches one when either set contains the other, even if their sizes differ.

We first discard the candidate with less support if the other covers at least $\tau_{\mathrm{ov}}$ of its pixels and meets minimum requirements for relative support area, relative score, and visible inlier fraction. We then rank the remaining candidates by their RGB-D scores in~\eqref{eq:rgbd}. A retained candidate $m$ suppresses $k$ if the spherical rule holds or $o_{km}\geq\tau_{\mathrm{ov}}$. Both surface tests require a minimum support size.

\begin{table*}[!t]
\centering
\centering
\caption{BOP-Classic. Metric6D ranks first on all four tasks with RGB and both 2D tasks with RGB-D.}\label{tab:classic}
\scriptsize\setlength{\tabcolsep}{1.8pt}\renewcommand{\arraystretch}{1.00}
\begin{tabular}{w{l}{\dimexpr0.072\linewidth-2\tabcolsep\relax}w{l}{\dimexpr0.224\linewidth-2\tabcolsep\relax}w{c}{\dimexpr0.088\linewidth-2\tabcolsep\relax}w{c}{\dimexpr0.088\linewidth-2\tabcolsep\relax}w{c}{\dimexpr0.088\linewidth-2\tabcolsep\relax}w{c}{\dimexpr0.088\linewidth-2\tabcolsep\relax}w{c}{\dimexpr0.088\linewidth-2\tabcolsep\relax}w{c}{\dimexpr0.088\linewidth-2\tabcolsep\relax}w{c}{\dimexpr0.088\linewidth-2\tabcolsep\relax}w{c}{\dimexpr0.088\linewidth-2\tabcolsep\relax}}
\toprule
\textbf{Input} & \textbf{Method} & \textbf{Mean} & \textbf{LM-O} & \textbf{T-LESS} & \textbf{TUD-L} & \textbf{IC-BIN} & \textbf{ITODD} & \textbf{HB} & \textbf{YCB-V} \\
\midrule
\rowcolor{groupbg}\multicolumn{10}{l}{\itshape 6D detection (AP)} \\
 & GigaPose + GenFlow~\cite{MetricGigaPose2024,MetricGenFlow2024} & \bopscore{57.53} & \bopscore{59.66} & \bopscore{56.47} & \bopscore{68.75} & \bopscore{43.93} & \bopscore{42.46} & \bopscore{70.68} & \bopscore{60.73} \\
 & Co-op (5 poses)~\cite{MetricCoop2025} & \bopscore{60.56} & \bopscore{63.69} & \bopscore{61.60} & \bopscore{65.77} & \bopscore{46.68} & \bopscore{50.39} & \bopscore{73.20} & \bopscore{62.58} \\
 & 3PT (single view)~\cite{Metric3PT2026} & \bopscore{66.0} & \bopscore{64.2} & \bopscore{\textbf{77.5}} & \bopscore{71.8} & \bopscore{37.1} & \bopscore{64.4} & \bopscore{79.6} & \bopscore{67.5} \\
 & 3PTv2 (single view)~\cite{Kalra2026ThreePTvTwo} & \bopscore{66.6} & \bopscore{66.4} & \bopscore{68.4} & \bopscore{78.0} & \bopscore{49.3} & \bopscore{60.5} & \bopscore{77.2} & \bopscore{66.1} \\
 & 3PTv2 (mixed views) & \bopscore{70.19} & \bopscore{66.40} & \bopscore{68.37} & \bopscore{77.98} & \bopscore{49.26} & \bopscore{\textbf{86.03}} & \bopscore{77.21} & \bopscore{66.08} \\
\rowcolor{oursbg}\cellcolor{white}\multirow{-6}{*}{\textbf{RGB}} & \textbf{Metric6D} (single view) & \bopwinner{72.16} & \bopwinner{73.10} & \bopscore{73.94} & \bopwinner{85.05} & \bopwinner{61.19} & \bopscore{57.48} & \bopwinner{83.96} & \bopwinner{70.37} \\
\addlinespace[2pt]
 & FreeZeV2.2~\cite{MetricFreeZeV22025} & \bopscore{83.26} & \bopscore{80.19} & \bopscore{77.75} & \bopscore{\textbf{98.84}} & \bopscore{72.01} & \bopscore{77.54} & \bopscore{85.42} & \bopscore{\textbf{91.09}} \\
 & WAPR.v2 (default)~\cite{MetricWAPR2026} & \bopscore{\textbf{83.33}} & \bopscore{78.81} & \bopscore{82.92} & \bopscore{95.70} & \bopscore{70.87} & \bopscore{\textbf{77.63}} & \bopscore{86.33} & \bopscore{91.07} \\
\rowcolor{oursbg}\cellcolor{white}\multirow{-3}{*}{\textbf{RGB-D}} & \textbf{Metric6D} & \bopscore{83.11} & \bopscore{\textbf{80.73}} & \bopscore{\textbf{84.35}} & \bopscore{96.55} & \bopscore{\textbf{72.10}} & \bopscore{70.89} & \bopscore{\textbf{86.37}} & \bopscore{90.78} \\
\midrule
\rowcolor{groupbg}\multicolumn{10}{l}{\itshape 6D localization (AR)} \\
 & GigaPose + GenFlow~\cite{MetricGigaPose2024,MetricGenFlow2024} & \bopscore{60.51} & \bopscore{63.09} & \bopscore{58.19} & \bopscore{66.41} & \bopscore{49.82} & \bopscore{45.31} & \bopscore{75.55} & \bopscore{65.16} \\
 & Co-op (5 poses)~\cite{MetricCoop2025} & \bopscore{68.18} & \bopscore{67.49} & \bopscore{68.21} & \bopscore{76.72} & \bopscore{58.87} & \bopscore{50.64} & \bopscore{85.59} & \bopscore{69.73} \\
\rowcolor{oursbg}\cellcolor{white}\multirow{-3}{*}{\textbf{RGB}} & \textbf{Metric6D} & \bopwinner{72.21} & \bopwinner{70.34} & \bopscore{\textbf{74.65}} & \bopwinner{82.83} & \bopwinner{63.47} & \bopwinner{56.38} & \bopwinner{87.12} & \bopwinner{70.71} \\
\addlinespace[2pt]
 & WAPR.v2 (default)~\cite{MetricWAPR2026} & \bopscore{82.44} & \bopscore{76.79} & \bopscore{82.64} & \bopscore{92.45} & \bopscore{70.68} & \bopscore{74.30} & \bopscore{89.11} & \bopscore{91.08} \\
 & FreeZeV2.2~\cite{MetricFreeZeV22025} & \bopscore{83.26} & \bopscore{77.69} & \bopscore{79.87} & \bopscore{\textbf{97.48}} & \bopscore{71.09} & \bopscore{75.42} & \bopscore{89.48} & \bopscore{91.77} \\
 & LingBot-PoseV2 (multi-detector) & \bopscore{\textbf{86.03}} & \bopscore{\textbf{80.12}} & \bopscore{\textbf{88.41}} & \bopscore{95.38} & \bopscore{\textbf{72.70}} & \bopscore{\textbf{79.38}} & \bopscore{\textbf{94.05}} & \bopscore{\textbf{92.14}} \\
\rowcolor{oursbg}\cellcolor{white}\multirow{-4}{*}{\textbf{RGB-D}} & \textbf{Metric6D} & \bopscore{83.11} & \bopscore{78.26} & \bopscore{84.28} & \bopscore{94.70} & \bopscore{72.66} & \bopscore{70.99} & \bopscore{89.67} & \bopscore{91.22} \\
\midrule
\rowcolor{groupbg}\multicolumn{10}{l}{\itshape 2D detection (box AP)} \\
 & MUSE~\cite{MetricMUSE2025} & \bopscore{53.33} & \bopscore{51.12} & \bopscore{49.42} & \bopscore{60.06} & \bopscore{33.67} & \bopscore{49.03} & \bopscore{61.63} & \bopscore{68.40} \\
 & 3PT-Detection & \bopscore{58.01} & \bopscore{57.62} & \bopscore{52.13} & \bopscore{66.79} & \bopscore{44.19} & \bopscore{51.53} & \bopscore{68.47} & \bopscore{65.34} \\
 & 3PTv2 & \bopscore{68.15} & \bopscore{61.64} & \bopscore{66.86} & \bopscore{83.35} & \bopscore{56.02} & \bopscore{56.40} & \bopscore{79.61} & \bopscore{73.19} \\
\rowcolor{oursbg}\cellcolor{white}\multirow{-4}{*}{\textbf{RGB}} & \textbf{Metric6D} & \bopwinner{75.57} & \bopwinner{69.48} & \bopwinner{76.35} & \bopwinner{87.63} & \bopwinner{67.28} & \bopscore{\textbf{60.10}} & \bopwinner{85.86} & \bopwinner{82.30} \\
\addlinespace[2pt]
 & CLON & \bopscore{55.17} & \bopscore{52.86} & \bopscore{55.20} & \bopscore{66.37} & \bopscore{35.81} & \bopscore{46.03} & \bopscore{62.82} & \bopscore{67.08} \\
\rowcolor{oursbg}\cellcolor{white}\multirow{-2}{*}{\textbf{RGB-D}} & \textbf{Metric6D} & \bopwinner{80.23} & \bopwinner{71.55} & \bopwinner{80.03} & \bopwinner{94.19} & \bopwinner{71.75} & \bopwinner{66.76} & \bopwinner{86.96} & \bopwinner{90.37} \\
\midrule
\rowcolor{groupbg}\multicolumn{10}{l}{\itshape Instance segmentation (mask AP)} \\
 & MUSE~\cite{MetricMUSE2025} & \bopscore{52.54} & \bopscore{47.67} & \bopscore{47.83} & \bopscore{57.33} & \bopscore{43.28} & \bopscore{39.12} & \bopscore{63.51} & \bopscore{69.02} \\
 & 3PT-Segmentation & \bopscore{53.59} & \bopscore{47.36} & \bopscore{\textbf{63.96}} & \bopscore{56.01} & \bopscore{31.91} & \bopscore{43.13} & \bopscore{68.02} & \bopscore{64.74} \\
 & 3PTv2 & \bopscore{56.88} & \bopscore{49.28} & \bopscore{57.23} & \bopscore{69.68} & \bopscore{42.68} & \bopscore{46.40} & \bopscore{68.68} & \bopscore{64.17} \\
 & SPOT & \bopscore{56.95} & \bopscore{\textbf{49.87}} & \bopscore{57.19} & \bopscore{60.09} & \bopscore{43.84} & \bopscore{\textbf{46.73}} & \bopscore{68.74} & \bopscore{72.16} \\
\rowcolor{oursbg}\cellcolor{white}\multirow{-5}{*}{\textbf{RGB}} & \textbf{Metric6D} & \bopwinner{59.27} & \bopscore{45.97} & \bopscore{60.34} & \bopwinner{73.47} & \bopwinner{44.63} & \bopscore{46.27} & \bopwinner{71.34} & \bopwinner{72.90} \\
\addlinespace[2pt]
 & CLON & \bopscore{54.33} & \bopscore{48.80} & \bopscore{53.46} & \bopscore{61.85} & \bopscore{46.53} & \bopscore{36.35} & \bopscore{64.01} & \bopscore{69.34} \\
\rowcolor{oursbg}\cellcolor{white}\multirow{-2}{*}{\textbf{RGB-D}} & \textbf{Metric6D} & \bopwinner{70.41} & \bopwinner{59.64} & \bopwinner{71.43} & \bopwinner{85.77} & \bopwinner{60.76} & \bopwinner{54.36} & \bopwinner{78.72} & \bopwinner{82.18} \\
\bottomrule
\end{tabular}
\end{table*}

\subsection{Multi-Task Prediction from Shared 3D Instances}
\label{sec:multitask}

All four tasks use the same set of 3D instances $\mathcal D$ (Fig.~\ref{fig:instances}(c)). For \emph{6D detection}, we report the identity, pose, and confidence of every retained instance. For \emph{6D localization}, the query specifies which models are present and how many instances to return for each. We select the highest-scoring instances of each requested model up to that count.

The two image tasks differ in how they treat occlusion. For \emph{2D detection}, the box must cover the entire object, including its occluded parts. We project each vertex $\mathbf X$ to $\pi(\mathbf K(\mathbf R\mathbf X+\mathbf t))$, where $\pi([x,y,z]^{\top})=[x/z,y/z]^{\top}$. The smallest axis-aligned box enclosing these projections gives the full object extent. For \emph{instance segmentation}, only visible pixels belong to the mask. A shared depth buffer assigns each pixel to the nearest rendered instance. Measured depth, when available, also reveals occlusions by objects missing from $\mathcal D$. Neither task requires a separate prediction head.

\begin{table*}[!t]
\centering
\begin{minipage}[t]{.491\textwidth}
\vspace{0pt}
\centering
\caption{BOP-Industrial. Metric6D leads 2D detection with RGB.}\label{tab:industrial}
\scriptsize\setlength{\tabcolsep}{1.15pt}\renewcommand{\arraystretch}{1.00}
\begin{tabular}{w{l}{\dimexpr0.104\linewidth-2\tabcolsep\relax}w{l}{\dimexpr0.246\linewidth-2\tabcolsep\relax}w{c}{\dimexpr0.150\linewidth-2\tabcolsep\relax}w{c}{\dimexpr0.145\linewidth-2\tabcolsep\relax}w{c}{\dimexpr0.165\linewidth-2\tabcolsep\relax}w{c}{\dimexpr0.190\linewidth-2\tabcolsep\relax}}
\toprule
\textbf{Input} & \textbf{Method} & \textbf{Mean} & \textbf{IPD} & \textbf{XYZ-IBD} & \textbf{ITODD-MV} \\
\midrule
\rowcolor{groupbg}\multicolumn{6}{l}{\itshape 6D detection (AP)} \\
 & 3PT-Pose & \bopscore{88.12} & \bopscore{98.45} & \bopscore{81.56} & \bopscore{84.35} \\
 & 3PTv2 & \bopscore{\textbf{91.58}} & \bopscore{\textbf{98.51}} & \bopscore{90.21} & \bopscore{\textbf{86.03}} \\
\rowcolor{oursbg}\cellcolor{white}\multirow{-3}{*}{\textbf{RGB}} & \textbf{Metric6D} & \bopscore{88.57} & \bopscore{97.46} & \bopwinner{91.03} & \bopscore{77.22} \\
\midrule
\rowcolor{groupbg}\multicolumn{6}{l}{\itshape 2D detection (box AP)} \\
 & 3PT-Detection & \bopscore{57.88} & \bopscore{63.39} & \bopscore{57.48} & \bopscore{52.78} \\
 & 3PTv2 & \bopscore{70.66} & \bopscore{74.51} & \bopscore{82.61} & \bopscore{54.87} \\
\rowcolor{oursbg}\cellcolor{white}\multirow{-3}{*}{\textbf{RGB}} & \textbf{Metric6D} & \bopwinner{85.43} & \bopwinner{92.97} & \bopwinner{89.97} & \bopwinner{73.36} \\
\bottomrule
\end{tabular}
\end{minipage}%
\hfill
\begin{minipage}[t]{.491\textwidth}
\vspace{0pt}
\centering
\caption{BOP-H3. Metric6D ranks first in both RGB tasks.}\label{tab:hthree}
\scriptsize\setlength{\tabcolsep}{1.15pt}\renewcommand{\arraystretch}{1.00}
\begin{tabular}{w{l}{\dimexpr0.104\linewidth-2\tabcolsep\relax}w{l}{\dimexpr0.232\linewidth-2\tabcolsep\relax}w{c}{\dimexpr0.152\linewidth-2\tabcolsep\relax}w{c}{\dimexpr0.164\linewidth-2\tabcolsep\relax}w{c}{\dimexpr0.174\linewidth-2\tabcolsep\relax}w{c}{\dimexpr0.174\linewidth-2\tabcolsep\relax}}
\toprule
\textbf{Input} & \textbf{Method} & \textbf{Mean} & \textbf{HOT3D} & \textbf{HOPEv2} & \textbf{HANDAL} \\
\midrule
\rowcolor{groupbg}\multicolumn{6}{l}{\itshape 6D detection (AP)} \\
 & 3PT-Pose & \bopscore{58.68} & \bopscore{55.33} & \bopscore{55.06} & \bopscore{65.65} \\
 & 3PTv2 & \bopscore{---} & \bopscore{---} & \bopscore{54.14} & \bopscore{67.64} \\
\rowcolor{oursbg}\cellcolor{white}\multirow{-3}{*}{\textbf{RGB}} & \textbf{Metric6D} & \bopwinner{69.35} & \bopwinner{67.15} & \bopwinner{67.42} & \bopwinner{73.48} \\
\midrule
\rowcolor{groupbg}\multicolumn{6}{l}{\itshape 2D detection (box AP)} \\
 & MUSE & \bopscore{41.83} & \bopscore{43.81} & \bopscore{45.96} & \bopscore{35.73} \\
 & 3PT-Detection & \bopscore{54.80} & \bopscore{48.36} & \bopscore{62.41} & \bopscore{53.64} \\
 & 3PTv2 & \bopscore{---} & \bopscore{---} & \bopscore{64.09} & \bopscore{70.26} \\
\rowcolor{oursbg}\cellcolor{white}\multirow{-4}{*}{\textbf{RGB}} & \textbf{Metric6D} & \bopwinner{73.47} & \bopwinner{66.24} & \bopwinner{81.22} & \bopwinner{72.96} \\
\bottomrule
\end{tabular}
\end{minipage}%

\end{table*}

\section{Experiments}
\label{sec:experiments}

\subsection{Experimental Setup}
\label{sec:setup}

\textit{BOP benchmarks.} We evaluate four tasks on 13 datasets from BOP-Classic, BOP-Industrial, and BOP-H3~\cite{Hodan2018BOP,Hodan2024BOP23,Nguyen2025BOP24}. 6D detection uses the mean of the average precision (AP) scores for maximum symmetry-aware surface distance (MSSD) and maximum symmetry-aware projection distance (MSPD). For 6D localization, average recall (AR) also considers visible surface discrepancy (VSD). Box and mask AP use IoU thresholds from 0.50 to 0.95 in steps of 0.05.

\textit{Reflective and transparent parts.} We use four or eight calibrated Ensenso grayscale views without depth on ROBI~\cite{Yang2021ROBI} and T-ROBI~\cite{Yang2026TROBI}. For $N$ annotated instances, we score the top $N$ poses unless noted. Recall is averaged across models for visibility above 75\%. We use a threshold of $0.1D$ for ADD-S and ADD$^*$. The joint criterion (5,10) requires translation and rotation errors below 5\,mm and $10^\circ$, respectively.

\textit{Implementation details.} The RGB pose refiner\ (\href{https://github.com/gaoxiang12/Metric6D/releases/tag/v1.0.0}{v1.0.0}, code revision \texttt{841e8ab}){} was trained on approximately 980,000 synthetic scenes containing 27,874 distinct 3D models. All benchmarks use the same weights without fine-tuning. We retain models by relative retrieval score (default $\tau_{\mathrm{amb}}=0.94$) and refine up to 12 initial poses per model over three iterations.

\subsection{Comparison with State-of-the-Art Methods}
\label{sec:main}

Tables~\ref{tab:classic}--\ref{tab:hthree} report BOP results as of December 24, 2026~\cite{BOPBoards}. For each task and modality, bold marks the best score shown and \textsuperscript{\textcolor{rankink}{\textbf{1st}}} highlights Metric6D’s first-place scores on the leaderboard.

\textit{BOP-Classic.} \method led all four RGB tasks (Table~\ref{tab:classic}). It surpassed single-view 3PTv2 by 5.56 AP in 6D detection. The mixed-view entry uses multiple views on ITODD.

\method gained 7.42 box AP and 2.40 mask AP over 3PTv2. In the RGB-D group, it led both 2D tasks and scored 83.11 AP and 83.11 AR on the 6D tasks.

\textit{BOP-Industrial.} With multi-view RGB, \method ranked first in 2D detection, outperforming 3PTv2 by 14.77 AP. In 6D detection, it trailed 3PTv2 by 3.01 AP (Table~\ref{tab:industrial}).

\textit{BOP-H3.} \method led the RGB rankings by 10.67 AP in 6D detection and 18.67 AP in 2D detection (Table~\ref{tab:hthree}). It also led 3PTv2 on both shared datasets, HOPEv2 and HANDAL.

\begin{table}[!t]
\caption{Multi-view recall (\%). We compute ADD-S over all mesh vertices using nearest neighbors. ADD$^*$ accounts for known symmetries. $^\dagger$All post-NMS predictions.}\label{tab:robi}
\centering\scriptsize\setlength{\tabcolsep}{1.4pt}\renewcommand{\arraystretch}{1.00}
\begin{tabular}{w{c}{\dimexpr0.105\linewidth-2\tabcolsep\relax}w{l}{\dimexpr0.211\linewidth-2\tabcolsep\relax}w{r}{\dimexpr0.123\linewidth-2\tabcolsep\relax}w{r}{\dimexpr0.107\linewidth-2\tabcolsep\relax}w{r}{\dimexpr0.112\linewidth-2\tabcolsep\relax}w{r}{\dimexpr0.123\linewidth-2\tabcolsep\relax}w{r}{\dimexpr0.107\linewidth-2\tabcolsep\relax}w{r}{\dimexpr0.112\linewidth-2\tabcolsep\relax}}
\toprule
\multirow{2}{*}{\textbf{Views}} & \multirow{2}{*}{\textbf{Method}} & \multicolumn{3}{c}{\textbf{ROBI}} & \multicolumn{3}{c}{\textbf{T-ROBI}} \\
\cmidrule(lr){3-5}\cmidrule(lr){6-8}
 & & ADD-S & ADD$^*$ & (5,10) & ADD-S & ADD$^*$ & (5,10) \\
\midrule
 & Active6D~\cite{Yang2026TROBI} & --- & 86.4 & 73.8 & --- & 93.4 & 79.4 \\
 & 3PT~\cite{Kalra2026ThreePTvTwo} & 81.3 & --- & 78.2 & 98.3 & --- & 95.8 \\
 & 3PTv2~\cite{Kalra2026ThreePTvTwo} & 92.2 & --- & 90.5 & 99.1 & --- & 98.5 \\
\rowcolor{oursbg}\cellcolor{white}\multirow{-4}{*}{4} & \textbf{Metric6D} & \textbf{92.59} & \textbf{91.03} & \textbf{90.78} & \textbf{100.00} & \textbf{99.06} & \textbf{99.06} \\
\midrule
 & Active6D~\cite{Yang2026TROBI} & --- & 90.9 & 80.0 & --- & 95.2 & 81.3 \\
\rowcolor{oursbg}\cellcolor{white}\multirow{-2}{*}{8} & \textbf{Metric6D} & --- & 96.13 & 96.75$^\dagger$ & --- & 100.00 & 100.00 \\
\bottomrule
\end{tabular}
\end{table}

\textit{ROBI and T-ROBI.} With four views, Metric6D outperforms 3PTv2 on both datasets in ADD-S recall and joint pose recall (Table~\ref{tab:robi}). On T-ROBI, we verify ambiguous $180^\circ$ flips geometrically. All 105 instances satisfy the ADD-S criterion and 104 meet both pose tolerances.

\subsection{Ablation Studies}
\label{sec:ablation}

We fix images and proposals on annotated subsets disjoint from the hidden tests and pool all frames to compute AP per dataset.

\subsubsection{Effect of Hierarchical Identity and Pose Modeling}
\label{sec:allocate}

\begin{table}[!t]
\caption{Initial poses by rank. AP on 60 LM-O and 620 T-LESS frames. Correct ID counts correctly classified ambiguous T-LESS regions.}\label{tab:budget}
\centering\scriptsize\setlength{\tabcolsep}{2.4pt}\renewcommand{\arraystretch}{1.00}
\begin{tabular}{w{c}{\dimexpr0.150\linewidth-2\tabcolsep\relax}w{c}{\dimexpr0.150\linewidth-2\tabcolsep\relax}w{r}{\dimexpr0.202\linewidth-2\tabcolsep\relax}w{r}{\dimexpr0.224\linewidth-2\tabcolsep\relax}w{r}{\dimexpr0.274\linewidth-2\tabcolsep\relax}}
\toprule
\textbf{Rank 1} & \textbf{Rank 2} & \textbf{LM-O AP} & \textbf{T-LESS AP} & \textbf{Correct ID} \\
\midrule
12 & 0 & 71.74 & 65.05 & 1,425/2,480 \\
24 & 0 & 71.75 & 65.24 & 1,425/2,480 \\
\rowcolor{oursbg}12 & 12 & \textbf{72.31} & \textbf{74.16} & \textbf{1,941/2,480} \\
\bottomrule
\end{tabular}
\end{table}

We vary how initial poses are allocated to visually ambiguous regions (Table~\ref{tab:budget}). On T-LESS, doubling the poses for the top-ranked model from 12 to 24 raises 6D detection AP from 65.05 to 65.24. Splitting the same 24 poses equally between the top two models raises AP to 74.16, a gain of 8.92 points.

Refining both models allows geometric alignment to correct the initial ranking. Among 2,480 ambiguous T-LESS regions matched to ground truth, model identification accuracy rises from 57.46\% after retrieval to 78.27\% after refinement and reranking.

\subsubsection{Effect of Pose Rescoring During Refinement}
\label{sec:verify}

\begin{table}[!t]
\caption{Pose rescoring with fixed initial poses. 6D detection AP on 48 LM-O and 100 T-LESS frames.}\label{tab:verify}
\centering\scriptsize\setlength{\tabcolsep}{2.4pt}\renewcommand{\arraystretch}{1.00}
\begin{tabular}{w{l}{\dimexpr0.550\linewidth-2\tabcolsep\relax}w{r}{\dimexpr0.210\linewidth-2\tabcolsep\relax}w{r}{\dimexpr0.240\linewidth-2\tabcolsep\relax}}
\toprule
\textbf{Score used for pruning} & \textbf{LM-O} & \textbf{T-LESS} \\
\midrule
Before update & 55.45 & 64.87 \\
\rowcolor{oursbg}After update & \textbf{72.09} & \textbf{72.89} \\
\bottomrule
\end{tabular}
\end{table}

The original score measures alignment before a pose update. We compare two pruning rules using identical proposals and initial poses (Table~\ref{tab:verify}). One retains the original scores. The other renders and scores each updated pose before pruning.

Rescoring raises 6D detection AP from 55.45 to 72.09 on LM-O and from 64.87 to 72.89 on T-LESS. These gains highlight the importance of ranking hypotheses by their current alignment with the image.

\subsubsection{Effect of Geometry-Aware Instance Selection}
\label{sec:instances}

\begin{table}[!t]
\caption{6D AP by ranking rule. Frame counts in parentheses.}\label{tab:rank}
\centering\scriptsize\setlength{\tabcolsep}{2.4pt}\renewcommand{\arraystretch}{1.00}
\begin{tabular}{w{l}{\dimexpr0.290\linewidth-2\tabcolsep\relax}w{r}{\dimexpr0.270\linewidth-2\tabcolsep\relax}w{r}{\dimexpr0.185\linewidth-2\tabcolsep\relax}w{r}{\dimexpr0.255\linewidth-2\tabcolsep\relax}}
\toprule
\textbf{Dataset} & \textbf{Appearance} & \textbf{Pose} & \textbf{Product} \\
\midrule
LM-O (92) & 67.84 & 69.94 & \textbf{73.23} \\
T-LESS (700) & 54.35 & \textbf{74.70} & 73.54 \\
HOPE (40) & 87.56 & 88.21 & \textbf{88.33} \\
YCB-V (48) & 67.85 & 70.91 & \textbf{71.47} \\
\bottomrule
\end{tabular}
\end{table}

\textit{Cross-model ranking.} With refined poses and the suppression rule fixed, we vary the ranking score (Table~\ref{tab:rank}). Pose confidence outperforms appearance alone on all four datasets. Their product yields the highest AP on LM-O, HOPE, and YCB-V.

\begin{figure}[!t]
\centering
\includegraphics[width=\linewidth]{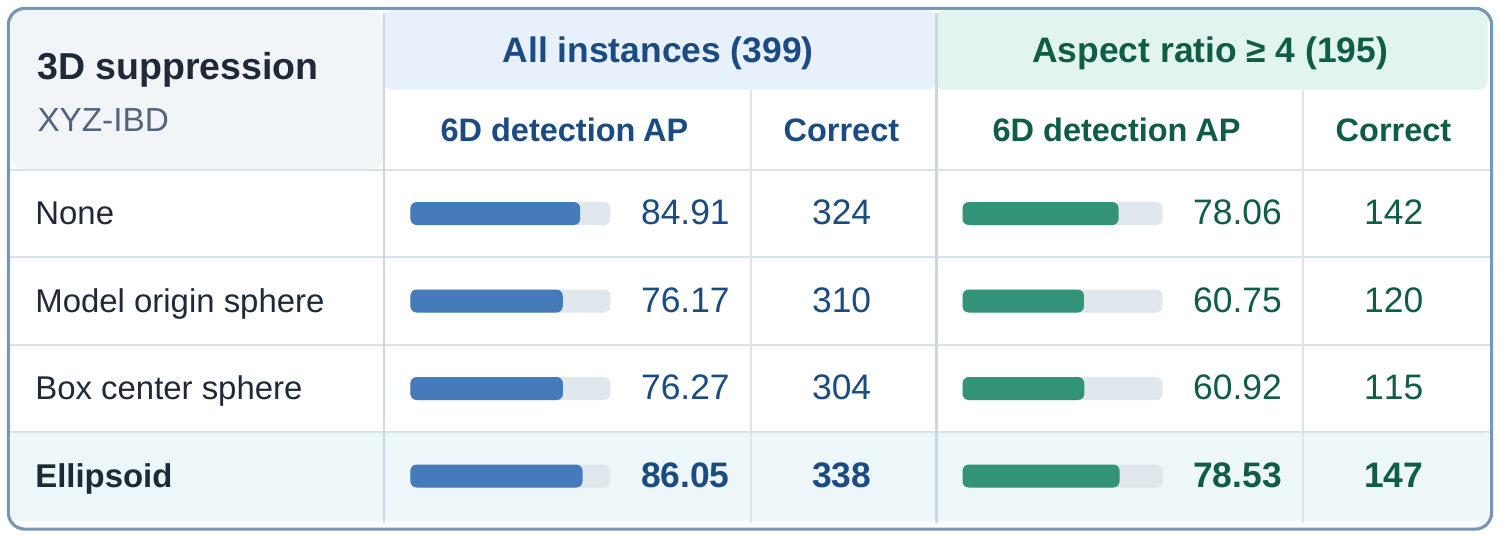}
\caption{\textbf{3D suppression on XYZ-IBD.} Correct detections satisfy $\mathrm{MSSD}<0.1D$. Aspect ratio is the longest box side divided by the shortest.}\label{fig:geo}
\end{figure}

\begin{figure}[!t]
\centering
\includegraphics[width=.90\linewidth]{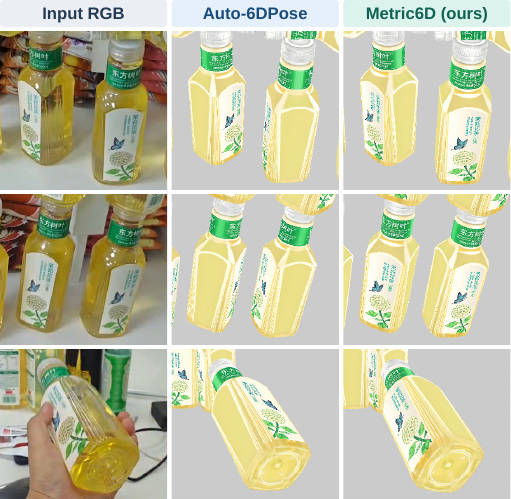}
\caption{\textbf{Bottle orientation.} Both methods use the same textured mesh.}\label{fig:real}
\end{figure}

\textit{3D duplicate suppression.} We test whether ellipsoidal suppression preserves nearby instances of the same model. We vary only the suppression rule for 818 candidates with fixed poses and scores from 15 XYZ-IBD validation scenes~\cite{Huang2025XYZIBD} (Fig.~\ref{fig:geo}).

Compared with a sphere of radius $0.25D$ centered at the model origin, ellipsoidal suppression improves 6D detection AP by 9.88 points overall and by 17.79 points for parts with an aspect ratio of at least four.

\subsubsection{Geometry-Driven Multi-Task Prediction}
\label{sec:boxes}

\begin{table}[!t]
\caption{Box AP. Occluded denotes visibility in $[10\%,50\%)$.}\label{tab:boxes}
\centering\scriptsize\setlength{\tabcolsep}{2.4pt}\renewcommand{\arraystretch}{1.00}
\begin{tabular}{w{l}{\dimexpr0.190\linewidth-2\tabcolsep\relax}w{l}{\dimexpr0.200\linewidth-2\tabcolsep\relax}w{r}{\dimexpr0.146\linewidth-2\tabcolsep\relax}w{r}{\dimexpr0.210\linewidth-2\tabcolsep\relax}w{r}{\dimexpr0.254\linewidth-2\tabcolsep\relax}}
\toprule
\textbf{Dataset} & \textbf{Targets} & \textbf{Count} & \textbf{SAM~3} & \textbf{Projection} \\
\midrule
LM-O & All & 675 & 52.41 & \textbf{71.22} \\
 & Occluded & 108 & 3.52 & \textbf{32.91} \\
\midrule
T-LESS & All & 4,661 & 62.32 & \textbf{76.62} \\
 & Occluded & 554 & 6.70 & \textbf{26.98} \\
\bottomrule
\end{tabular}
\end{table}

The same 3D instances used for pose estimation also yield 2D boxes. To isolate the effect of projection under occlusion, we fix the instances and scores and evaluate both SAM~3 boxes and projected mesh boxes against full-object annotations (Table~\ref{tab:boxes}).

Projection improves box AP by 18.81 points on LM-O and 14.30 on T-LESS. The larger gains under heavy occlusion (29.39 and 20.28 points) suggest that refined poses help recover hidden object boundaries.

\subsection{Real-World Experiments}
\label{sec:real}

To isolate pose estimation, we compare Metric6D and \href{https://github.com/ShouzhiZhao/Auto-6DPose}{Auto-6DPose} on 32 RGB frames with masks and candidate identities fixed by the Metric6D front end.

In Fig.~\ref{fig:real}, the two methods predict similar silhouettes, yet the estimated orientations differ by about $90^\circ$ around the bottle axis. Metric6D places the label on the same face as in the image, whereas Auto-6DPose places it on a different face.

\subsection{Limitations}
\label{sec:limitations}

If retrieval discards the correct model, pose refinement cannot recover it. Retaining more candidate models reduces this risk but increases the computational cost of rendering and refinement.

\section{Conclusion}
\label{sec:conclusion}

We presented \method, a hierarchical framework for zero-shot 3D object perception. Separating model retrieval from orientation estimation preserves competing identities and multiple poses per model. A bidirectional transformer estimates local correspondences for pose refinement and reassesses alignment after each update to guide hypothesis selection. \method then ranks the candidate models by combining their appearance scores with the confidence of their best refined poses. Shape-aware 3D suppression helps distinguish nearby instances from duplicate detections. The same 3D instances support 6D detection and localization, while mesh projection and visibility reasoning yield full-object boxes and visible instance masks. A single RGB model trained on synthetic images supports all four tasks and can incorporate depth at inference without retraining.

% References generated with IEEEtran.bst
% Generated by IEEEtran.bst, version: 1.14 (2015/08/26)


\begin{thebibliography}{10}
\providecommand{\url}[1]{#1}
\csname url@samestyle\endcsname
\providecommand{\newblock}{\relax}
\providecommand{\bibinfo}[2]{#2}
\providecommand{\BIBentrySTDinterwordspacing}{\spaceskip=0pt\relax}
\providecommand{\BIBentryALTinterwordstretchfactor}{4}
\providecommand{\BIBentryALTinterwordspacing}{\spaceskip=\fontdimen2\font plus
\BIBentryALTinterwordstretchfactor\fontdimen3\font minus
  \fontdimen4\font\relax}
\providecommand{\BIBforeignlanguage}[2]{{%
\expandafter\ifx\csname l@#1\endcsname\relax
\typeout{** WARNING: IEEEtran.bst: No hyphenation pattern has been}%
\typeout{** loaded for the language `#1'. Using the pattern for}%
\typeout{** the default language instead.}%
\else
\language=\csname l@#1\endcsname
\fi
#2}}
\providecommand{\BIBdecl}{\relax}
\BIBdecl

\bibitem{Xiang2018PoseCNN}
Y.~Xiang, T.~Schmidt, V.~Narayanan, and D.~Fox, ``{PoseCNN: A Convolutional
  Neural Network for 6D Object Pose Estimation in Cluttered Scenes},''
  arXiv:1711.00199, 2018.

\bibitem{Hodan2018BOP}
T.~Hoda{\v{n}} \emph{et~al.}, ``{BOP: Benchmark for 6D Object Pose
  Estimation},'' in \emph{Proc. Eur. Conf. Comput. Vis. (ECCV)}, 2018, pp.
  19--35.

\bibitem{Hodan2024BOP23}
------, ``{BOP Challenge 2023 on Detection, Segmentation and Pose Estimation of
  Seen and Unseen Rigid Objects},'' in \emph{Proc. IEEE/CVF Conf. Comput. Vis.
  Pattern Recognit. (CVPR)}, 2024, pp. 5610--5619.

\bibitem{MetricEPOS2020}
T.~Hoda{\v{n}}, D.~Barath, and J.~Matas, ``{EPOS: Estimating 6D Pose of Objects
  with Symmetries},'' in \emph{Proc. IEEE/CVF Conf. Comput. Vis. Pattern
  Recognit. (CVPR)}, 2020.

\bibitem{MetricCosyPose2020}
Y.~Labb{\'e}, J.~Carpentier, M.~Aubry, and J.~Sivic, ``{CosyPose: Consistent
  Multi-View Multi-Object 6D Pose Estimation},'' in \emph{Proc. Eur. Conf.
  Comput. Vis. (ECCV)}, 2020, pp. 574--591.

\bibitem{Su2022ZebraPose}
Y.~Su \emph{et~al.}, ``{ZebraPose: Coarse to Fine Surface Encoding for 6DoF
  Object Pose Estimation},'' arXiv:2203.09418, 2022.

\bibitem{MetricSurfEmb2022}
R.~L. Haugaard and A.~G. Buch, ``{SurfEmb: Dense and Continuous Correspondence
  Distributions for Object Pose Estimation with Learnt Surface Embeddings},''
  in \emph{Proc. IEEE/CVF Conf. Comput. Vis. Pattern Recognit. (CVPR)}, 2022,
  pp. 6749--6758.

\bibitem{Liu2025GDRNPP}
X.~Liu \emph{et~al.}, ``{GDRNPP: A Geometry-Guided and Fully Learning-Based
  Object Pose Estimator},'' \emph{IEEE Trans. Pattern Anal. Mach. Intell.},
  2025.

\bibitem{MetricFoundPose2024}
E.~P. {\"O}rnek \emph{et~al.}, ``{FoundPose: Unseen Object Pose Estimation with
  Foundation Features},'' in \emph{Proc. Eur. Conf. Comput. Vis. (ECCV)}, 2024.

\bibitem{MetricSAM6D2024}
J.~Lin, L.~Liu, D.~Lu, and K.~Jia, ``{SAM-6D: Segment Anything Model Meets
  Zero-Shot 6D Object Pose Estimation},'' in \emph{Proc. IEEE/CVF Conf. Comput.
  Vis. Pattern Recognit. (CVPR)}, 2024, pp. 27\,906--27\,916.

\bibitem{Metric3PT2026}
A.~Kalra \emph{et~al.}, ``{3D-Object Perception Transformer (3PT)},'' in
  \emph{Proc. IEEE/CVF Conf. Comput. Vis. Pattern Recognit. (CVPR)}, 2026, pp.
  25\,777--25\,787.

\bibitem{MetricFreeZeV22025}
A.~Caraffa, D.~Boscaini, and F.~Poiesi, ``{Accurate and Efficient Zero-Shot 6D
  Pose Estimation with Frozen Foundation Models},'' arXiv:2506.09784, 2025.

\bibitem{Liu2023Gen6D}
Y.~Liu \emph{et~al.}, ``{Gen6D: Generalizable Model-Free 6-DoF Object Pose
  Estimation from RGB Images},'' arXiv:2204.10776, 2023.

\bibitem{Sun2022OnePose}
J.~Sun \emph{et~al.}, ``{OnePose: One-Shot Object Pose Estimation without CAD
  Models},'' arXiv:2205.12257, 2022.

\bibitem{MetricCNOS2023}
V.~N. Nguyen \emph{et~al.}, ``{CNOS: A Strong Baseline for CAD-based Novel
  Object Segmentation},'' in \emph{Proc. IEEE/CVF Int. Conf. Comput. Vis.
  Workshops (ICCVW)}, 2023, pp. 2134--2140.

\bibitem{MetricMUSE2025}
S.~Cho, S.~Park, and I.~Oh, ``{MUSE: Model-based Uncertainty-aware Similarity
  Estimation for Zero-Shot 2D Object Detection and Segmentation},''
  arXiv:2510.17866, 2025.

\bibitem{MetricGigaPose2024}
V.~N. Nguyen, T.~Groueix, M.~Salzmann, and V.~Lepetit, ``{GigaPose: Fast and
  Robust Novel Object Pose Estimation via One Correspondence},'' in \emph{Proc.
  IEEE/CVF Conf. Comput. Vis. Pattern Recognit. (CVPR)}, 2024, pp. 9903--9913.

\bibitem{MetricBOPDistrib2024}
B.~Meden \emph{et~al.}, ``{BOP-Distrib: Revisiting 6D Pose Estimation
  Benchmarks for Better Evaluation under Visual Ambiguities},''
  arXiv:2408.17297, 2024.

\bibitem{MetricMegaPose2022}
Y.~Labb{\'e} \emph{et~al.}, ``{MegaPose: 6D Pose Estimation of Novel Objects
  via Render \& Compare},'' in \emph{Proc. Conf. Robot Learn. (CoRL)}, 2022.

\bibitem{MetricFoundationPose2024}
B.~Wen, W.~Yang, J.~Kautz, and S.~Birchfield, ``{FoundationPose: Unified 6D
  Pose Estimation and Tracking of Novel Objects},'' in \emph{Proc. IEEE/CVF
  Conf. Comput. Vis. Pattern Recognit. (CVPR)}, 2024, pp. 17\,868--17\,879.

\bibitem{MetricZePHyR2021}
B.~Okorn, Q.~Gu, M.~Hebert, and D.~Held, ``{ZePHyR: Zero-shot Pose Hypothesis
  Rating},'' in \emph{Proc. IEEE Int. Conf. Robot. Autom. (ICRA)}, 2021, pp.
  14\,141--14\,148.

\bibitem{MetricDeepIM2018}
Y.~Li \emph{et~al.}, ``{DeepIM: Deep Iterative Matching for 6D Pose
  Estimation},'' in \emph{Proc. Eur. Conf. Comput. Vis. (ECCV)}, 2018.

\bibitem{MetricCIR2022}
L.~Lipson, Z.~Teed, A.~Goyal, and J.~Deng, ``{Coupled Iterative Refinement for
  6D Multi-Object Pose Estimation},'' in \emph{Proc. IEEE/CVF Conf. Comput.
  Vis. Pattern Recognit. (CVPR)}, 2022, pp. 6728--6737.

\bibitem{MetricGenFlow2024}
S.~Moon, H.~Son, D.~Hur, and S.~Kim, ``{GenFlow: Generalizable Recurrent Flow
  for 6D Pose Refinement of Novel Objects},'' in \emph{Proc. IEEE/CVF Conf.
  Comput. Vis. Pattern Recognit. (CVPR)}, 2024, pp. 10\,039--10\,049.

\bibitem{MetricCoop2025}
------, ``{Co-op: Correspondence-based Novel Object Pose Estimation},'' in
  \emph{Proc. IEEE/CVF Conf. Comput. Vis. Pattern Recognit. (CVPR)}, 2025, pp.
  11\,622--11\,632.

\bibitem{Caraffa2024FreeZe}
A.~Caraffa, D.~Boscaini, A.~Hamza, and F.~Poiesi, ``{FreeZe: Training-Free
  Zero-Shot 6D Pose Estimation with Geometric and Vision Foundation Models},''
  in \emph{Proc. Eur. Conf. Comput. Vis. (ECCV)}, 2024, pp. 414--431.

\bibitem{Huang2024MatchU}
J.~Huang \emph{et~al.}, ``{MatchU: Matching Unseen Objects for 6D Pose
  Estimation from RGB-D Images},'' in \emph{Proc. IEEE/CVF Conf. Comput. Vis.
  Pattern Recognit. (CVPR)}, 2024, pp. 10\,095--10\,105.

\bibitem{MetricAlignPose2025}
A.~{\v{S}}. Mike{\v{s}}t{\'i}kov{\'a} \emph{et~al.}, ``{AlignPose:
  Generalizable 6D Pose Estimation via Multi-view Feature-metric Alignment},''
  arXiv:2512.20538, 2025.

\bibitem{Kalra2026ThreePTvTwo}
A.~Kalra \emph{et~al.}, ``{3PTv2: Zero-Shot 3D-Object Perception Transformer
  for Robotics},'' in \emph{Proc. Conf. Robot Learn. (CoRL)}, 2026.

\bibitem{DINOv3}
O.~Siméoni \emph{et~al.}, ``{DINOv3},'' arXiv:2508.10104, 2025.

\bibitem{SAM3}
N.~Carion \emph{et~al.}, ``{SAM 3: Segment Anything with Concepts},''
  arXiv:2511.16719, 2026.

\bibitem{Ranftl2021DPT}
R.~Ranftl, A.~Bochkovskiy, and V.~Koltun, ``{Vision Transformers for Dense
  Prediction},'' in \emph{Proc. IEEE/CVF Int. Conf. Comput. Vis. (ICCV)}, 2021,
  pp. 12\,179--12\,188.

\bibitem{Besl1992ICP}
P.~J. Besl and N.~D. McKay, ``{A Method for Registration of 3-D Shapes},''
  \emph{IEEE Trans. Pattern Anal. Mach. Intell.}, vol.~14, no.~2, pp. 239--256,
  1992.

\bibitem{Nguyen2025BOP24}
V.~N. Nguyen \emph{et~al.}, ``{BOP Challenge 2024 on Model-Based and Model-Free
  6D Object Pose Estimation},'' in \emph{Proc. IEEE/CVF Conf. Comput. Vis.
  Pattern Recognit. Workshops (CVPRW)}, 2025.

\bibitem{MetricWAPR2026}
Y.~Wang \emph{et~al.}, ``{WAPR: A Foundation Model for Wide-Angle Refinement in
  Unseen Object Pose Estimation},'' arXiv:2610.09535, 2026.

\bibitem{Yang2021ROBI}
J.~Yang, Y.~Gao, D.~Li, and S.~L. Waslander, ``{ROBI: A Multi-View Dataset for
  Reflective Objects in Robotic Bin-Picking},'' in \emph{Proc. IEEE/RSJ Int.
  Conf. Intell. Robots Syst. (IROS)}, 2021, pp. 9788--9795.

\bibitem{Yang2026TROBI}
J.~Yang, W.~Xue, S.~Ghavidel, and S.~L. Waslander, ``{Active 6D Pose Estimation
  for Textureless Objects Using Multi-View RGB Frames},'' \emph{Int. J. Robot.
  Res.}, vol.~45, no.~12, pp. 1896--1922, 2026.

\bibitem{BOPBoards}
{BOP Benchmark}, ``Leaderboards for model-based detection, localization and
  segmentation of unseen objects,''
  \url{https://bop.felk.cvut.cz/leaderboards/}, snapshot of Dec. 24, 2026.

\bibitem{Huang2025XYZIBD}
J.~Huang \emph{et~al.}, ``{XYZ-IBD: Benchmarking Robust 6D Object Pose
  Estimation under Real-World Industrial Complexity},'' arXiv:2506.00599, 2026.

\end{thebibliography}
\end{document}